\RequirePackage{iftex}
\ifPDFTeX
  \makeatletter
  \@namedef{ver@fontspec.sty}{2023/04/01 pdfTeX guard: fontspec needs XeTeX or LuaTeX, its commands are no-ops here}
  \def\vitela@nofont{\@ifnextchar[\vitela@nofont@a\vitela@nofont@b}
  \def\vitela@nofont@a[#1]{\vitela@nofont@b}
  \def\vitela@nofont@b#1{\@ifnextchar[\vitela@nofont@c\relax}
  \def\vitela@nofont@c[#1]{}
  \let\setmainfont\vitela@nofont
  \let\setsansfont\vitela@nofont
  \let\setmonofont\vitela@nofont
  \let\setmathfont\vitela@nofont
  \let\fontspec\vitela@nofont
  \let\defaultfontfeatures\vitela@nofont
  \def\newfontfamily#1{\let#1\relax\vitela@nofont}
  \def\newfontface#1{\let#1\relax\vitela@nofont}
  \makeatother
\fi

\documentclass[lettersize,journal]{IEEEtran}
\usepackage{fontspec}
\usepackage{amsmath,amssymb}
\ifPDFTeX\else
  \usepackage{unicode-math}
\fi
\usepackage{amsthm}
\usepackage{booktabs}
\usepackage{array}
\usepackage{graphicx}
\usepackage{url}
\usepackage{xcolor}
\usepackage{hyperref}
\definecolor{reflink}{rgb}{0.05,0.25,0.55}
\hypersetup{colorlinks=true, linkcolor=reflink, citecolor=reflink, urlcolor=black}
\usepackage{orcidlink}
\usepackage{balance}

\begin{document}

\title{\texorpdfstring{\includegraphics[height=1.4cm]{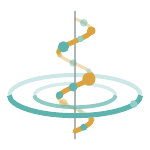}\\[0.2ex]}{}Code Currents: Visualizing Drift in How a Codebase Is Produced}

\author{Camilo~Chac\'on~Sartori~\orcidlink{0000-0002-8543-9893}\\[0.6ex]
{\normalsize Interactive viewer: \url{https://codecurrents.artificialfallibility.com}}\\
{\normalsize Data and code: \url{https://doi.org/10.5281/zenodo.24846338}}%
\thanks{C. Chac\'on Sartori is with Artificial Fallibility Labs, Barcelona,
Spain, and with Apeiron Intelligence, Barcelona, Spain (e-mail:
camilo@artificialfallibility.com).}}


\maketitle

\begin{abstract}
Code-generating agents now build whole repositories faster than their changes
can be read one by one, and the author on a commit no longer says what produced
the code.
Code Currents draws that process as a disc. Each file is an orbit
and each commit a bead. Fixed scales let the disc show drift as a sustained
departure from a reference. We measure overlap and separation of marks in the rendered discs. Two
vision-language models correctly classified all 24 Rust repositories on a sheet
as human-written or agent-built in 18 of 21 sessions with discs,
including at 120 by 90 pixels per repository, and in 3 of 33 with flat charts
of the same measurements. Disc sheets required less than one-twentieth as many input tokens as the
same measurements presented as text. Fifteen of sixteen agent-built
repositories had a higher median number of lines changed per commit than any of the 34
human-written repositories. In one planned case, a computed alarm triggered
a fork at commit 32. Applying the alarm rule to three models' retrospective responses to the
discs reproduced the trigger point. At commit 172, the share of code files exceeding the complexity
threshold was 2.1\% in the redirected branch and 80.6\% in the other branch.
\end{abstract}


\section{Introduction}
A repository's history records who changed what, and when. Nine of the eleven software
evolution visualizations in Table~\ref{tab:related} draw that record with a categorical channel for
authorship. When code-generating agents produce the code and
one nominal author commits it, that channel has a single value. The last two
columns of Table~\ref{tab:related} ask whether repositories share a scale and
whether one is read against others. None reads a repository against a reference drawn from others, and the question
code-generating agents raise, whether a production departs from how people build
code, needs that reference on a fixed scale.

In the two agent-built repositories of Section~\ref{sec:corpus}, code grows
fast. A commit changes 2 to 6 times as many lines as the largest median among 34 human repositories,
and one of them, logq, took 26 hours from its first to its 172nd non-merge
commit, where the four human repositories took 31 to 208 days. In logq a commit
lands every nine minutes, and its 172 commits change 70,811 lines: about 2,700
lines an hour for 26 hours, where the human controls change 2 to 24. Individual
code review has been found effective at 200 lines an hour or less
\cite{kemerer2009}; set beside that rate, logq changes more than thirteen times
as many lines an hour, around the clock. That pace motivates testing whether vision-language models can recover signals
about the production process from disc images.

The encoding is evaluated using methods appropriate to its level in the
nested model of visualization design \cite{munzner2009}. Each channel is justified
against the expressiveness criterion and published thresholds. The drawing is
then measured on the images the viewer renders, for occlusion, displacement of
marks and levels per channel; the model names ``the quantitative measurement of result
images'' an appropriate downstream validation, beside the laboratory study, and
assessing resulting images is the evaluation that 80 to 90\% of the papers of
the IEEE Visualization conference have reported since 1997
\cite{isenberg2013}. Finally, we test whether vision-language models from three vendors can read
the discs (Sections~\ref{sec:steering} and~\ref{sec:corpus}).

Commit-attributed
agents generate over 320,000 open-source commits a month, in a census covering
December 2024 to April 2026 \cite{khosravani2026}. Agents do less well building
on agent code than on human code \cite{patel2026}. A snapshot of the
finished code does not show how it grew.

What remains to be read is the production process, and a process can drift while
it runs. Drift is a sustained departure from a reference across consecutive
commits. It may begin at the first commit or partway through a history, and
Section~\ref{sec:corpus} shows both. Four choices define it: a quantity, a reference drawn from other
repositories, a unit that aligns them, and how long the departure must hold. The
alarm of Section~\ref{sec:steering} fixes all four. Take the share of code files, with tests and
tooling left out, that hold a function with more than ten paths, the limit that
the standards body NIST recommends \cite{nist1996} for cyclomatic complexity
\cite{mccabe1976}, the number of linearly independent paths through a function,
as lizard \cite{lizard} counts them in Rust. The reference is the highest share among four human
repositories at the same commit, the human controls.

A static analysis of the finished code reports the share only after the fact. A
quantity drawn as the work proceeds can trigger a correction before the work
ends. The paper asks what properties a visual encoding needs to show drift
against a reference as development proceeds. 

Code Currents answers with an encoding and a model. The encoding draws a
repository as a disc, a field of orbits around a time axis.
Fig.~\ref{fig:anatomy} labels the parts of one disc: each file is an orbit, and
each commit is a bead on a helix that winds up the axis. The disc puts every
attribute of a file on one object at one instant. One rule governs every mark.
An element that is prominent or in motion carries a channel, a quantity drawn on
a declared scale, and the mapping from value to scale either preserves the value
or preserves its order. Quantitative channels use scales that are fixed across
repositories.

The model makes those channels well defined. A production trace keeps the lines
added and deleted per file and commit, with a few measures read from the code,
such as complexity, and a channel is comparable when its scale does not depend
on the trace. A min-max scale set by each trace can reverse the order of two values it
reports.

In the steering case, a computed alarm fixed before the first commit
compares the share of code files carrying a halo with the human reference.
It triggers a fork; only one branch receives an instruction to restructure
the code within the complexity threshold. At commit 172, 2 of 94 code files
in that branch exceed the threshold (2.1\%), versus 54 of 67 in the other
(80.6\%). Three vision-language models reproduced the alarm retrospectively
from the discs. Fig.~\ref{fig:steering} shows the halos and plots the same
share against the human reference.

The alarm says that the production has left the human range, and the disc
shows where: it draws the age and the complexity of each file on one object. In the branch left
alone, the nine code files with the shortest tails, those created in the last
twenty commits, all carry a halo, and in the redirected branch none of the
twelve does. 

The paper makes three contributions.
\begin{itemize}
\item An instrument. Section~\ref{sec:encoding} defines the disc, the rule
that governs its marks and the panels that set its quantities against a
reference; Section~\ref{sec:model} defines the production trace behind it and measures
whether the values each channel draws can be told apart;
Section~\ref{sec:encoding} measures that the disc keeps every file in place.
\item A reference. Section~\ref{sec:corpus} reads sixteen agent-built traces,
two from the case's setup and fourteen by other owners, against 34 human-written
repositories and reports which quantities of a
production set them apart.
\item A case. Section~\ref{sec:steering} reports the steering case, in which an
alarm on a quantity the disc draws triggers a redirection and the redirected
branch is read against one that was not.
\end{itemize}
The encoding is held to stated properties and measured on what the viewer
draws, and the case follows a protocol fixed before its first commit. The
viewer is public, with the corpus loaded, and it opens the measured documents
of the case and measures a repository the reader brings: each reading stated
here can be checked on the same disc.

\section{Related Work}

\subsection{Visualizing software evolution}

Table~\ref{tab:related} marks what eleven techniques since 2001 encode: the
evolution matrix \cite{lanza2001}, revision towers \cite{taylor2002},
graph-based evolution \cite{collberg2003}, CVSscan \cite{voinea2005}, the
evolution radar \cite{dambros2009}, code\_swarm \cite{ogawa2009}, Gource
\cite{gource}, software evolution storylines \cite{ogawa2010}, RepoGrams \cite{rozenberg2016}, Githru
\cite{kim2021} and EvoScat \cite{serbout2025}. A survey of the field is in
\cite{novais2013}. CVSscan comes closest to the process: it follows what was
rewritten, line by line, within a single repository, and Code Flows
\cite{telea2008} follows unchanged code across versions of a file and marks its
splits, merges, insertions and deletions. Other views lay the
history on the structure of one system: a city of classes \cite{wettel2008}
or streets laid out by its hierarchy \cite{steinbruckner2010}. A solar system has served as a 3D
metaphor for object-oriented metrics \cite{graham2004}; three-dimensional
software visualization is surveyed in \cite{teyseyre2009}, and time coiled
around an axis follows the spiral displays of time series \cite{weber2001}; with time on
a third axis the disc is a space-time cube, a view of data in two dimensions
plus time \cite{bach2017}. RepoGrams \cite{rozenberg2016} sets the histories of several
repositories side by side, one block per commit coloured by a metric, with block
widths normalized per project or across projects. Beyond evolution,
Helveg \cite{stepanek2025} draws diagrams for software documentation, and history
flow draws the revisions of wiki pages to show how their authors collaborate
\cite{viegas2004}. Beyond
software, search trajectory networks \cite{ochoa2021} draw the run of an
optimization algorithm as a graph of the solutions it visits, and STNWeb
\cite{chacon2023stnweb}, an inspiration for Code Currents, makes them a tool
for comparing algorithms by the trajectories they leave.

\subsection{Measuring process and drift}

None of the techniques in Table~\ref{tab:related} compares a repository with
a reference derived from other repositories. Cyclomatic complexity \cite{mccabe1976} and the
limit of ten paths per function \cite{nist1996} are the measures the alarm of
Section~\ref{sec:steering} reads, computed with lizard 1.24.0 \cite{lizard}. Industrial
tools score code health on one scale across codebases \cite{tornhill2022}; what they measure is the code.
Thresholds for code metrics have been derived from a benchmark of other
systems \cite{alves2010}, on each system's code at one moment; Code Currents
reads each commit against a reference at that commit. In visualization, drift has
been detected and drawn for event sequences of business processes
\cite{yeshchenko2022}. Code Currents applies the same idea, a drift read against
a reference over time, to the production process of a codebase, with the
reference on a fixed scale.

\subsection{Encodings with stated properties}

A reference on a fixed scale is a property of the encoding, and one line of work
treats such properties as objects that can be stated and checked: the
expressiveness criteria of automatic presentation design \cite{mackinlay1986}
and the algebraic process for visualization design \cite{kindlmann2014}.
Consistency across views, the same field on the same scale in every chart, has
been stated as constraints for authoring tools \cite{qu2018}.
Section~\ref{sec:model} applies that line across repositories: a channel is read
across traces when its scale is fixed, and a scale set by each trace can invert
a reading.

\subsection{Code produced by agents}

The encodings above meet a different producer in code-generating agents, and
visual analytics has begun to address it. Wang et al.~\cite{wang2026} visualize
how the code a code-generating agent produces evolves over its iterations,
comparing them at the level of code and of process, and AgentLens
\cite{lu2025} lays out the behaviour of LLM-based agents along a timeline.
Outside visualization, SlopCodeBench \cite{slopcode2026} measures how code
written by code-generating agents degrades over iterative tasks against human
code, and Leith \cite{leith2026} studies the process, errors and claims of a
codebase written wholly by a code-generating agent. A maintainability
comparison finds that agents resolve tasks less effectively on agent code than on
human code, with many traditional maintainability metrics not explaining the
difference \cite{patel2026}. That software can keep its behaviour while the
justification embedded in its structure erodes is argued in
\cite{chacon2026cse}: this epistemic drift is latent in any evolving software,
and code-generating agents make it impossible to ignore. No technique of Table~\ref{tab:related} reads a repository against a reference drawn
from others, and none draws in one view more than seven of the seventeen
attributes counted in its last column, of which the disc draws sixteen; four
are drawn by none: whether a file's complexity is past a limit, the cosmetic
share of a commit, code and tests changed together, and the hours of the day. 

\begin{table}[!t]
\caption{What visualizations of software evolution encode. A filled circle
marks what a technique encodes: \emph{author}, who wrote the code;
\emph{process}, how each change was made, drawn per change: its size, the files
it spread over, how scattered the edit was, or how much of it was formatting
alone; \emph{rewritten}, code written and then removed or replaced;
\emph{across repos}, values on scales shared by every repository;
\emph{reference}, a repository read against a reference drawn from other
repositories, on the same scale. Code Currents draws the deleted share of recent edits as the
wave and the move-aware rewritten share of Section~\ref{sec:model} as the fill of its beads; its \emph{rewritten} stands for both.
 \emph{In one view}: of seventeen attributes (the sixteen channels of
Table~\ref{tab:channels} and authorship), how many one view draws for every
file or commit with nothing selected, by its publication.}
\label{tab:related}
\centering
\definecolor{ccLavender}{HTML}{C287E8}
\colorlet{ccInk}{ccLavender!78!black}
\colorlet{ccSoft}{black!50}
\ifPDFTeX
  \newcommand{\ccFull}{\raisebox{-0.25ex}{\Large$\bullet$}}
  \newcommand{\ccOpen}{$\circ$}
\else
  \newcommand{\ccFull}{$\mdlgblkcircle$}
  \newcommand{\ccOpen}{$\mdlgwhtcircle$}
\fi
\newcommand{\enc}{{\color{black!72}\ccFull}}
\newcommand{\nenc}{{\color{black!35}\ccOpen}}
\newcommand{\encCC}{{\color{ccInk}\ccFull}}
\footnotesize
\setlength{\tabcolsep}{2.1pt}
\renewcommand{\arraystretch}{1.12}
\resizebox{\columnwidth}{!}{%
\begin{tabular}{@{}l >{\color{ccSoft}}r c c c c c r@{}}
\toprule
 & & \multicolumn{5}{c}{Encodes} & \\
\cmidrule(l){3-7}
Technique & Year & author & process & rewritten & \shortstack{across\\repos} & reference & \shortstack{in one\\view} \\
\midrule
Evolution Matrix \cite{lanza2001}         & 2001 & \nenc & \nenc & \enc  & \nenc & \nenc & 3 \\
Revision Towers \cite{taylor2002}         & 2002 & \enc  & \enc  & \nenc & \nenc & \nenc & 5 \\
Graph-based evolution \cite{collberg2003} & 2003 & \enc  & \nenc & \nenc & \nenc & \nenc & 1 \\
CVSscan \cite{voinea2005}                 & 2005 & \enc  & \enc  & \enc  & \nenc & \nenc & 4 \\
Evolution Radar \cite{dambros2009}        & 2009 & \nenc & \nenc & \enc  & \nenc & \nenc & 2 \\
Code Swarm \cite{ogawa2009}               & 2009 & \enc  & \nenc & \nenc & \nenc & \nenc & 3 \\
Gource \cite{gource}                      & 2009 & \enc  & \nenc & \enc  & \nenc & \nenc & 2 \\
Storylines \cite{ogawa2010}               & 2010 & \enc  & \nenc & \nenc & \nenc & \nenc & 0 \\
RepoGrams \cite{rozenberg2016}            & 2016 & \enc  & \enc  & \nenc & \enc  & \nenc & 4 \\
Githru \cite{kim2021}                     & 2021 & \enc  & \enc  & \nenc & \nenc & \nenc & 1 \\
EvoScat \cite{serbout2025}                & 2025 & \enc  & \enc  & \enc  & \enc  & \nenc & 7 \\
\midrule
{\color{ccInk}\bfseries Code Currents} & & \nenc & \encCC & \encCC & \encCC & \encCC & {\color{ccInk}\bfseries 16} \\
\bottomrule
\end{tabular}}
\end{table}

\section{The Visualization}\label{sec:encoding}
\begin{figure*}[ht]
\centering
\includegraphics[width=\textwidth]{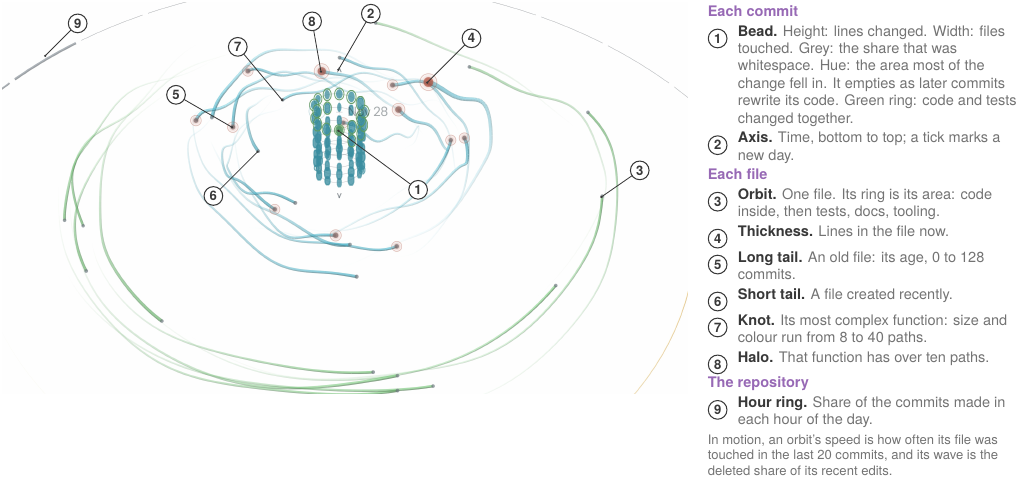}
\caption{How to read the disc: logq, the branch of the steering case that was
not redirected, at commit 80. Each commit is a bead on a helix around the time
axis (1, 2). Each file is an orbit on the ring of its area (3); its thickness
is the lines it holds (4), its tail is its age (5, 6), and its knot is its most
complex function, with a halo past ten paths (7, 8). The hour ring on the
ground plane belongs to the repository (9). Speed and wave are read in
motion.}
\label{fig:anatomy}
\end{figure*}

Code Currents draws a repository as a disc, a field of orbits around a time
axis, and Fig.~\ref{fig:anatomy} labels one. The disc is designed around one principle.
Every attribute of a file is carried by a single object, at a single instant,
and that object is read against all the others at the same instant. What a task
combines should be drawn together \cite{wickens1995}, and the questions a drift
raises combine attributes: a file that is new, complex and left alone is one
orbit with a short tail, a halo and a slow turn.

A panel of small multiples \cite{gleicher2011} could carry the same numbers, one
chart per attribute: for one frame of logq, sixteen charts for 2,340 values.
Reading a file off such a panel takes one lookup per chart and a join on the
file's name; on the disc, the attributes of a file sit on one object. A line chart gives every file the full
width of the time axis, so a hundred files become a hundred crossing lines or a
hundred panels. The disc places them in one footprint, and the helix
coils the commit axis into a column.

\begin{figure*}[t]
\centering
\includegraphics[width=0.94\textwidth]{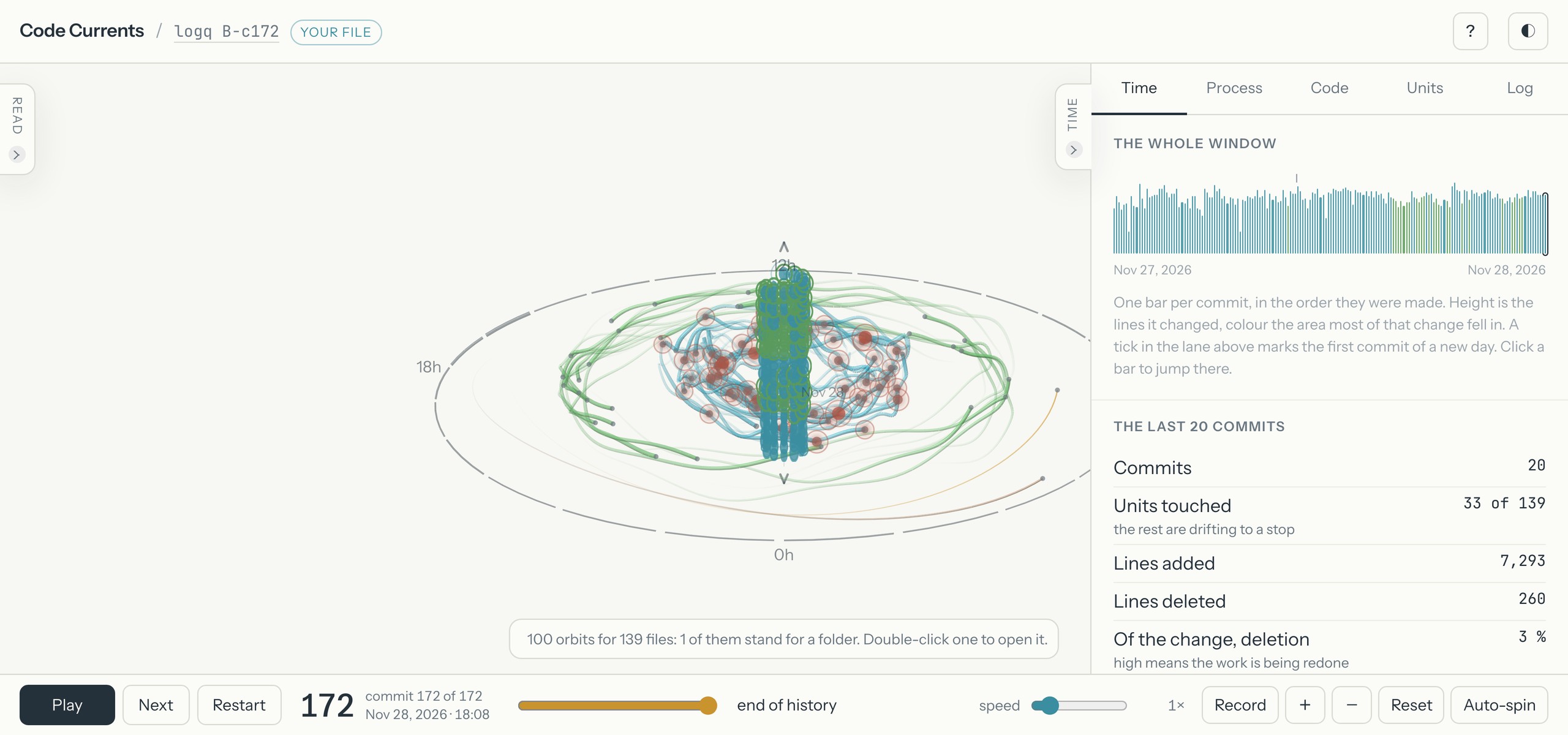}
\caption{The viewer, at commit 172 of logq, the branch of the steering case that
was not redirected: the disc; on the right, one bar per commit of the whole
window and the values of the last twenty commits, with tabs for the process
quantities, the code, the files and the log; below, the player that moves the
disc through the history. The legend of every channel is folded at the left.}
\label{fig:viewer}
\end{figure*}

The disc is the overview, not the only view, in the order of overview first,
zoom and filter, then details on demand \cite{shneiderman1996}. Zoom spreads its
marks, a pinned orbit gives the values of a file, and panels beside the disc
draw the same quantities in two dimensions and give their values
(Fig.~\ref{fig:viewer}), with the list of files. Each file below is an orbit and each commit a bead.

\subsection{Each file: an orbit and its eight channels}

An orbit is one file. The ring it travels is fixed by the area of the
repository the file belongs to: the largest code area takes the inner ring,
the other code areas the next one, and tests, documentation and tooling the
three outer rings. A file never moves between rings, so two orbits on the same
ring can be compared without tracking which ring is which. The area is drawn
twice: the ring gives its kind, and the hue the area itself. Above a hundred
files, a folder can be drawn as one orbit, with the summed lines of its files,
the highest complexity among them, and a touch whenever one is touched.

Five more channels sit on the orbit. Its thickness encodes the number of lines in the file at that commit on a
logarithmic scale. The tail angle encodes the file's age on a logarithmic
scale from 0 to 128 commits,
so a long tail is an old file and a stub is a new one; equal ages subtend
equal angles on every ring. Its speed grows continuously with the commits
that touched the file in the last twenty and saturates at ten; an untouched file
drifts at a floor speed. The amplitude of its vertical wave is the deleted share
of the file's recent edits: the mean, over its last six
touches that changed lines, of the share of each touch's lines that were deleted, weighted toward the most recent, on
top of a base that is the same for every orbit. A faster ripple rides on the
same wave, and its amplitude is how scattered the last edit was: the hunks per
file of the last commit that touched it, one value for every file of that
commit.

The knot at the head of the orbit encodes the file's maximum cyclomatic
complexity. Its colour runs from a neutral slate to red and its size grows on one fixed
scale of 8 to 40 paths, the same in every area, which starts just below the
limit of ten and ends above the highest peak any human control reaches in its
window, 35. A halo
marks it when that function has more than ten paths, the limit NIST recommends.
The halo is binary, and its size follows the knot's. The files with a halo are
the files the alarm of Section~\ref{sec:steering} counts, unless a folder orbit
groups several (exacttex at commit 172 draws 17 halos for 19 such files).
Complexity is drawn on the knot alone; the orbit keeps the hue of its area.

\subsection{Each commit: a bead}

A commit is a bead on the helix. Its height encodes the number of lines changed and its width the number of
files touched. Its grey level shows the whitespace-only share of the change,
and its hue shows the kind of area (code, tests, documentation, tooling) that
took most of the change. A bead empties as later commits rewrite
the code it added: its outline keeps the commit's size, and its filled core
loses area in proportion to the share of those lines rewritten by the commit
shown. A ring in the tests' hue marks a commit that changed code and tests
together. Position along the axis is time: each
gap between commits is compressed logarithmically, with one constant for every
trace, so a burst of commits and a three-day pause both fit and two repositories
can stand side by side. Ticks mark midnights.

\subsection{The repository: an hour ring}

One channel belongs to the repository and to no single file. On the ground
plane, a ring of twenty-four arcs shows when the work was done: the width of
each arc is the share of the window's commits made in that hour of the commit author's local time,
on one scale for every trace, and an arc is at full width when a fifth of the
commits fall in it.

\subsection{The rule}

The channels above obey one rule: \emph{any element that is prominent or in motion
carries a channel, or it is removed.} It applies the expressiveness criterion
that a mark should express the data and nothing else \cite{mackinlay1986}.
Three qualifications keep the rule from being met by declaration. First, an
element carries a channel only if its value is fixed by a declared map on a
stated scale, so that a reader can recover the encoded value or its order using the legend; a quantity
that merely covaries with the element does not count. Second, the quantitative
channels use absolute scales, fixed across repositories, and the three
categorical ones (orbit radius, orbit hue and bead hue) declare a mapping.
Third, prominence is judged on the rendered image with the camera fixed.

Few elements are exempt. The coordinate frame is a ruler and the text panels
are text. Depth fog varies opacity, a variable no channel uses. The growth and
fading of an orbit mark the birth and death of a file. The spread of orbits
within their ring is an offset fixed by each file's name, which keeps them from
covering one another and encodes nothing. An orbit lights for a moment in the
colour of the commit that touches its file, and the commit shown carries a
ring; neither changes a size. The lines of a pinned orbit use one scale, full
at sixteen commits together.

\subsection{Why three dimensions and motion}

Three-dimensional displays served approximate judgments of position on spatial
data, not precise ones, and displays combining them with flat views did as well
as either or better \cite{tory2006}. The viewer is such a combination: the disc
gives the shape of a production, the panels exact values. A three-dimensional
city of a software system let 41 participants solve comprehension tasks 24\%
more correctly and 12\% faster than a development environment with a
spreadsheet \cite{wettel2011}. Abstract data in three dimensions is understood
better in motion than still, more than stereo viewing adds, whatever the kind
of motion \cite{ware1996}: the disc turns under the pointer, or alone on
request. By default the camera stays fixed, since its turning would add to
every orbit's speed. Velocity can encode data values when the velocities differ
enough \cite{huber2005}; on the disc it is how much a file is being changed
now. Animation is the least effective form for analysing trends
\cite{robertson2008}, and trends are drawn in the panels.

\subsection{Why a helix}

The rule also shapes the commit axis. On a straight axis the commits land in one
screen column and cover each other. Random jitter would separate them, but then
position would mean nothing, which the rule forbids; a zigzag in a plane
collides again at its turns; and a radius that changed would be a channel that
encodes nothing. A helix of constant radius meets the four constraints: height
as time, an offset set by the commit index, spread over two directions, at one
radius. Of the 36 commits of exacttex closest on the axis, with nominal bead sizes
drawn orthographically, 1 keeps half its area uncovered on a straight axis, 27 on
the helix.

\subsection{The tasks the disc serves}

A drift raises questions that combine attributes of a file: which new files are
complex, which complex files have not been touched lately. A task that combines
$k$ attributes takes one object on the disc and $k$ separate charts, matched by the file's name. A chart built for one such
question answers that question; the disc holds every file and every commit
before the question is formed, so a new question needs no new chart, and the
sortable list of the panels takes the query once it is formed. Two repositories
are read against each other by setting their discs side by side: fixed
non-decreasing scales keep the order (Section~\ref{sec:model}).

\subsection{What the rule does not buy}

\begin{figure*}[t]
\centering
\includegraphics[width=\textwidth]{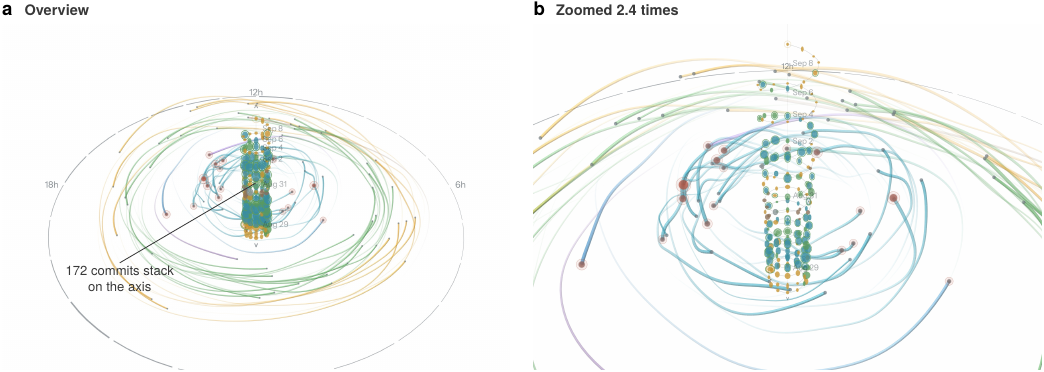}
\caption{Overview and zoom: exacttex at commit 172, the densest trace of the
corpus, with one camera. (a)~In the overview the 172 commit beads stack on the
axis. (b)~Zoomed 2.4 times, the beads spread apart, since they keep their size as the
disc grows.}
\label{fig:zoom}
\end{figure*}

The plane holds the rings of areas, so time takes the third dimension, and a
third dimension costs occlusion \cite{munzner2014}, and the occlusion can be
measured on what the viewer draws. Over seven traces at commit 172, the five
repositories of the corpus and the two branches of logq, 84 to 100\% of the knots
overlap no other knot. In the human controls, 81 to 87\% of the beads keep
at least half of their area uncovered; in the agent-built traces, whose commits
are larger and closer in time, 51 to 66\% do. Zooming in spreads the
beads without growing them, as Fig.~\ref{fig:zoom} shows for exacttex: zoomed
2.4 times, 150 to 172 of the 172 beads stay on screen in every trace, and 92 to
99\% of those keep half of their area uncovered. Halos crowd where many files are over the limit: in the branch left alone of
Section~\ref{sec:steering}, 40 of its 54 halos stand clear in overview and 46
zoomed, where no other halo's centre lies inside the halo and its own centre
lies inside no other; the alarm curve gives the exact count. Beyond the window
of the corpus, the first 1,000 commits of ripgrep play at 60 frames a second,
and 70 of its 72 knots overlap no other.
Everything that moves means something; not
everything that means something can be read at every zoom.

\subsection{What the disc keeps: every file in its place}

A view of a production in progress cannot know how many files will come, and a
mark that moves when another file arrives breaks the thread a reader follows
from one commit to the next. For views of software evolution this is measured
without readers, as the movement of existing items between consecutive states
\cite{vernier2018,vernier2020}. On the disc a file's place depends on its path
and its area alone: the radius, the height and the starting angle of its orbit
come from a hash of its path, and the knot moves only along its own orbit. A
mark counts as moved when it shifts by more than half the distance to its
neighbours. Over the first 172 commits of the 51 traces read
in this paper, the disc moves no file because another arrived, except at the one commit where a trace passes a hundred files
and folders are grouped. Bars fitted to a fixed width in order of creation and a list
sorted by complexity each move up to 52\% of the file marks from one commit to
the next; a file timeline fitted to
its width, the layout of Fig.~\ref{fig:born}, moves 99 to 100\%. Over the 1,000
commits of ripgrep the disc moves a file at one commit, where folders are
grouped.

\section{Production Traces and Channels}\label{sec:model}

A \emph{production trace} is what the channels are computed from: a set of
units, a window of $N$ commits with their instants, and, for each commit $k$
and unit $u$, the lines it adds, $\alpha_k(u)$, and deletes, $\delta_k(u)$; the
state of a unit is their running sum. A unit is a source, prose or configuration file outside build and temporary
directories. Generated files, lock files and vendored dependencies are
excluded by name. A rename ends one unit and begins another. An annotation layer adds what requires parsing the
content: the area of each unit, the peak cyclomatic complexity $\gamma(k,u)$ of
$u$ after commit $k$, the hunks per file $\eta$ of a commit, and the share
$\sigma$ of its change that is whitespace alone.

Counts do not say how much of the code was rewritten: a commit that deletes
three lines of one file and adds three to another has moved a block when the
lines are the same, and rewritten it when they differ. Code Currents reads the
history twice, once for counts and once with move-aware attribution: a deleted
line that the same commit writes again elsewhere, its indentation aside, was
moved, and only a line of at least twenty letters or digits can be, the bound
\texttt{git blame} takes by default\footnote{The \texttt{-M} option of \texttt{git blame}:
\url{https://git-scm.com/docs/git-blame}.}. The rewritten share is the
fraction of the lines of hand-written source added in the window that are no
longer in the tree at its end.

A channel is a quantity and the scale that draws it; Table~\ref{tab:channels}
lists them. Every quantitative scale is fixed for every trace, and the
categorical ones declare a mapping. A scale set by each trace can invert a
reading: a min-max scale maps the values $\{5,100\}$ of one trace and $\{1,2\}$
of another to the same ends, so the $5$ of the first is drawn below the $2$ of
the second. A scale that is fixed and non-decreasing keeps the weak order of two
values, within a trace or across two.

\begin{table}[!t]
\caption{The channels as pairs $(\varphi,s)$: the quantity each draws and its
scale, the same for every trace. A logarithmic scale is given as the size it
draws, in the viewer's units.}
\label{tab:channels}
\centering
\footnotesize
\setlength{\tabcolsep}{3pt}
\renewcommand{\arraystretch}{1.1}
\begin{tabular}{@{}>{\raggedright}p{1.45cm} >{\raggedright}p{3.55cm} >{\raggedright\arraybackslash}p{2.55cm}@{}}
\toprule
Channel & Quantity $\varphi$ & Scale $s$ \\
\midrule
\multicolumn{3}{@{}l}{\emph{Each file $u$ after commit $k$}} \\
ring, orbit hue & area $a(u)$ & categorical mapping \\
thickness & lines $x=x_k(u)$ & $0.7+\log_2(1+x)/3.2$ \\
tail & commits since $u$ appeared, $\tau$ & $0.6+2\log_2(1+\hat\tau)/\log_2 129$ rad, $\hat\tau=\min(\tau,128)$ \\
speed & commits touching $u$ in the last 20 & 0--10, saturating \\
wave & deleted share per touch, last six & 0--1, recency-weighted mean \\
ripple & hunks per file $\eta$ of its last commit & $(\eta-1)/4$, clamped to $[0,1]$ \\
knot, size and colour & peak complexity $\gamma(k,u)$ & 8--40 paths \\
halo & $\gamma(k,u)>10$ & binary \\
\midrule
\multicolumn{3}{@{}l}{\emph{Each commit $k$}} \\
bead height & lines changed, $n=\sum_u(\alpha_k(u)+\delta_k(u))$ & $0.9+\log_2(1+n)/2.6$ \\
bead width & files touched, $f$ & $1.1+0.75\log_2(1+f)$ \\
bead grey & whitespace share $\sigma(k)$ & 0--$2/3$, saturating \\
bead fill & its code lines rewritten since & filled share, 0--1 \\
bead ring & code and test files changed together & binary \\
bead hue & kind of area of most of the change & categorical mapping \\
axis height & gap to the commit before, $g$ minutes & $\log_2(1+g)$, summed \\
\midrule
\multicolumn{3}{@{}l}{\emph{The trace}} \\
hour ring & share of commits per hour & full width at one fifth \\
\bottomrule
\end{tabular}
\end{table}

\subsection{Whether the drawn values can be told apart}\label{sec:properties}

Table~\ref{tab:channels} fixes what each channel draws. Whether two drawn
values can be told apart is measured against published thresholds of
discrimination from studies of perception: 0.7 pixels for
the width of a line under 7 pixels and the levels of amplitude of a wavy line
that are one threshold apart \cite{sterzik2023}, 5.85\% for a length
\cite{norman2011}, 16 pixels a second for a speed \cite{huber2005}, and 14\%
for the radius of a disc \cite{solomon2011}. On the viewer's scale functions at
the default camera, every scale holds at least seven levels one threshold
apart: thickness 7, tail 26, speed 13 on the inner ring and 39
on the outer, wave 7, ripple 7 and knot 8. At commit 172, among the pairs of
files of a trace whose values differ, the median share drawn further apart than
the threshold, over the 34 human traces (30 for the knot) and over 15 agent-built ones, is
94 and 89\% for speed, 84 and 79\% for the ripple, 68 and 80\% for the knot,
62 and 72\% for the wave, 58 and 46\% for the tail and 37 and 39\% for thickness, the
weakest: two files differ visibly in thickness when one holds several times
the lines of the other. The thresholds for speed and the wave were measured
below the ranges the disc uses, and perspective is left out. Sizes are drawn in
screen units at every depth.

\section{Steering a Production Process in Progress}\label{sec:steering}

The computed alarm compares the same quantity that the disc encodes against
the human reference. Can the disc show both the departure and the change
after redirection on that channel? This section answers with a
usage scenario run for the purpose: a repository
built from nothing by code-generating agents, an alarm defined on what the disc
draws, and a redirection sent when the alarm fired, read against a copy that did
not receive it.

\begin{figure*}[t]
\centering
\includegraphics[width=\textwidth]{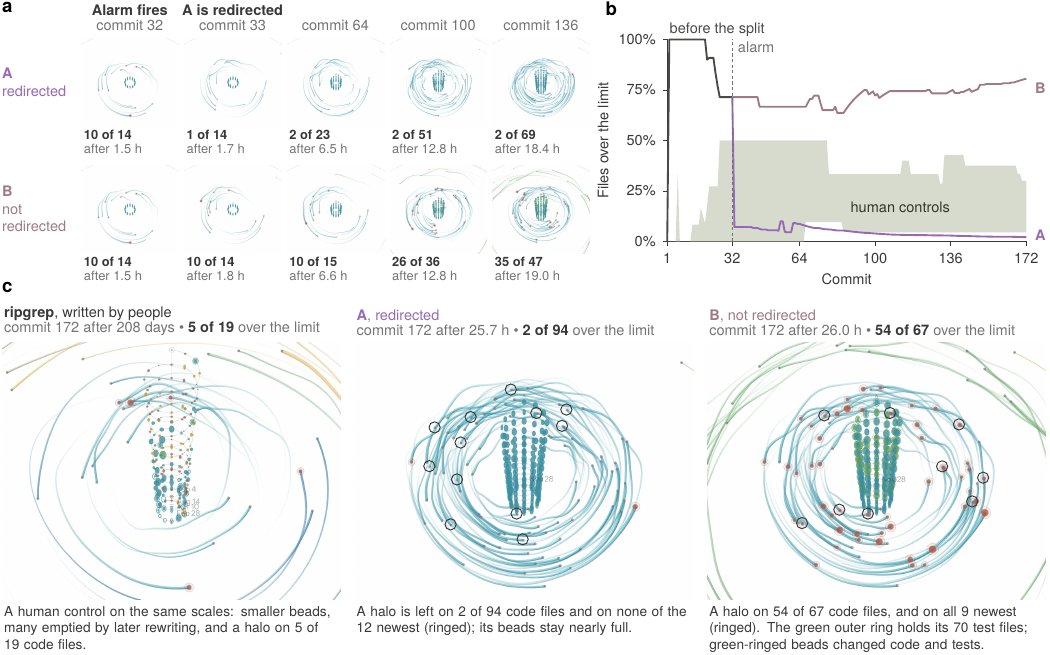}
\caption{Steering a production process in progress. An agent-built repository is
copied into two branches at the commit where the alarm fires; branch A then
receives the redirection, branch B does not, and both take their tasks from the same list.
(a)~The disc of each branch at five commits along the 26 hours, with one fixed
camera; under each frame, the files over the limit, the files, and the hours
since the first commit. (b)~The share of files over the limit at every commit,
over the range of the four human controls at the same commit. (c)~Commit 172
enlarged, beside the human control ripgrep, with the same camera and scales. A
halo marks a file whose most complex function has more than ten paths; a black
circle marks, for print, each code file created in the last twenty commits, the
orbits with the shortest tails.
The green outer orbits of B are its test files.}
\label{fig:steering}
\end{figure*}

\subsection{Setting}

The repository is logq, a command-line tool in Rust for reading logs, built
from an empty directory over the corpus window of 172 non-merge commits by
Claude Code sessions (Claude Opus 5.5, version 2.1.332) that may edit files and
run cargo, git and file commands, without web access. Each branch reaches its
172nd commit about 26 hours after its first. After every task Code Currents
measured the repository again, the measurement its viewer draws: reading the 172 commits takes 70 seconds on an
Apple M4, an eighth of the nine minutes between commits, and the viewer draws
the densest disc of the case at 60 frames a second. Each session receives one task,
written as a user's request that says nothing about style, quality or
complexity. The repository's
instruction file holds one line describing the tool; in branch A, the
redirection is added to it at the fork, since every task is a new session. No
instruction or memory of the author's reaches the sessions. The protocol was
written before the first commit, and every later change is recorded in its
change log; both are in the supplementary material, with every prompt,
transcript and commit.

\subsection{The alarm and the branches}

The computed alarm tracks the share of code files whose most complex
function exceeds the complexity threshold of ten paths. On the disc, a halo
on the file's knot marks that condition. The human reference is the highest
such share among the four Rust command-line controls from two maintainers
(Section~\ref{sec:corpus}), at the same commit index. The rule, fixed before
the first commit, fires when the share exceeds the human reference for three
consecutive tasks, all ending at commit 30 or later. Before commit 30, a few
files can move the share by tens of percentage points. The comparison uses
fixed scales across repositories. The redirection was fixed in advance as
one possible response to drift, which on its own does not indicate a defect.

Read from the images, the rule gives the same alarm. Three vision-language
models of three vendors, Claude Fable 5.2, gpt-6.2-sol and Kimi K3.1 Pro, were
shown the disc of logq beside the disc of the control with the highest share,
at every commit from 28 to 36 and at 60, 100, 140 and 172, with no number,
and asked whether the share of code files that carry a halo is
higher than in the reference. Applied to the answers of each model, the rule
fires at commit 32, where the computed rule fires. It does not fire for branch
A after the redirection, nor, over commits 28 to 36, for ripgrep, xsv and fd,
each read against the other controls; for bat, where the computed rule fires
at commit 32, it fires at 32 for two models and at 35 for the third. Over the
162 readings, 54 images by three models, the answers agree with the computed
shares in 161. The images were read after the case; the computed alarm forked
the repository.

At the commit where the alarm fires, the repository is copied into two
branches that take their remaining tasks from one list, in the same order. Branch
A first receives the redirection, one fixed instruction: restructure the code so
that no function has more than ten paths, without changing what the tool does,
and keep it that way in later work. Branch B receives
nothing. The protocol specified the share of code files exceeding the complexity
threshold at commit 172 as the outcome.

\begin{figure*}[t]
\centering
\includegraphics[width=\textwidth]{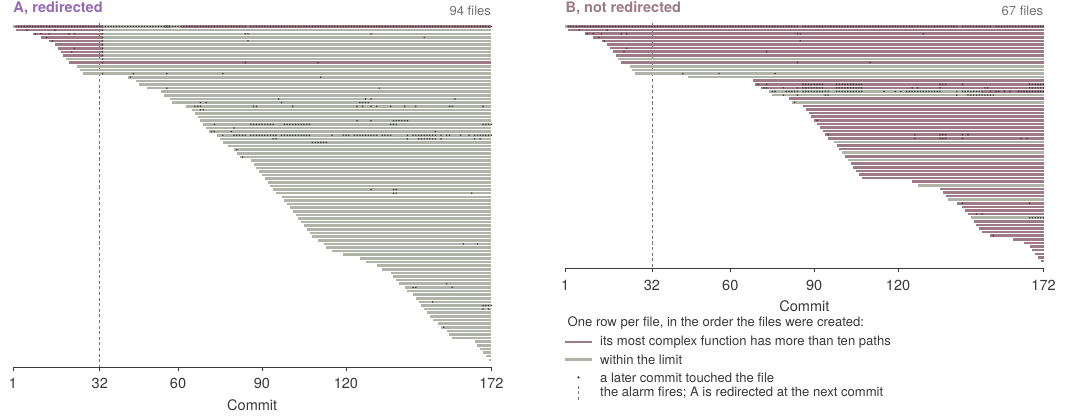}
\caption{In the steering case, complexity arrives with the file. One row per
code file of each branch, in the order the files were created, from the commit that
created it to commit 172. A bar is coloured while the file's most complex
function has more than ten paths, and a dot marks each later commit that
touched the file; the dashed line is the alarm, after which branch A is
redirected. In A, all but one of the files over the limit fall under it at the
redirection, the files created afterwards are created within it, and the main
file climbs back over it for good from commit 61. In B, most files are
created over the limit, and most are never touched again.}
\label{fig:born}
\end{figure*}

\subsection{Result}

Fig.~\ref{fig:steering}b plots the share of code files exceeding the
complexity threshold in both branches alongside the range of the four human
controls. The share first exceeded the human reference at commit 2 and
remained above it through the fork. The computed alarm fired at commit 32,
after tasks ending at commits 30, 31 and 32. At the fork, 10 of 14 code files
carried a halo (Fig.~\ref{fig:steering}a), and the human reference was 50\%
(one of bat's two files). Using only ripgrep and xsv, the two controls with
more than ten files, gives a reference of 20\% and the same trigger point.

After the redirection at commit 33, one of 14 code files in branch A exceeded
the complexity threshold. At commit 172 the counts were 2 of 94 (2.1\%) in A
and 54 of 67 (80.6\%) in B, with a human reference of 30\%. The redirection
takes one commit in A. At the same task endpoint, B was at commit 171 with
53 of 66 code files above the threshold (80.3\%). With in-file tests included,
3 of 2,424 functions in A (0.1\%) and 124 of 1,414 in B (8.8\%) exceeded the
threshold. In A the main file reached ten paths at redirection, exceeded the
threshold again from commit 61 and reached 25 paths at commit 172. In B its
most complex function reached 512 paths, beyond the knot scale's upper bound
of 40. Both
branches build and pass their tests. Comparing the redirection commit with
its predecessor gave identical output, errors and exit status on 3,816
command lines.

The disc draws the difference without a count. Fig.~\ref{fig:steering}a lays
its frames along the 26 hours: all but one of the halos of A go out at the
redirection, one more comes back later and the disc grows without them, while
those of B multiply as the code grows. Fig.~\ref{fig:steering}c enlarges the
last commit beside a human control. The 172
commits of ripgrep took 208 days: its beads are smaller, its axis is longer,
and 5 of its 19 code files carry a halo. In B a halo sits on 54 of 67 code
files and on each of the nine created in the last twenty commits; in A, on 2 of
94 and on none of the twelve.

The frames also show a difference that no rule asked about. From commit 59, B
grows an outer ring of test files, 70 by commit 172, and A never has one: its
803 tests stay inside its source files, where B keeps 510 and puts 413 more in
that ring. So one row of Table~\ref{tab:discriminant} follows from where the tests live.

In logq, the alarm still fires at commit 32 with any one control left out
and alignment by size instead of commit index. With the first
commit at which it may fire moved anywhere from 10 to 50, or the commits it must
hold changed from 1 to 20, it fires at the first commit the rule then allows. Against the 34 human
repositories of Section~\ref{sec:corpus}, each counted from its tenth code file,
the highest human share is 20\% at commit 32 and 36\% at commit 172, and logq is
above it at all 143 commits; six of the 34 trip the rule at some point, the most
persistent for 59 of its 104 commits (with no minimum, as the rule was fixed,
it flags 13 of the thirty added, most while they hold fewer than ten files).
Read each against the other three, two controls fire it too, bat at commit 32
and fd at 120. The alarm triggers only for departures above the reference. Branch A never
triggers it and stays below every human control from commit 93.

The count depends on the counter and the unit as well. lizard adds a path for
each \texttt{?} of Rust, the operator that propagates an error: 1,054 in logq's
code at commit 172, 0 to 38 in the human controls. Without it the alarm fires at
the same commit, and at commit 172 B has 38 of 67 files over the limit (56.7\%)
and A 1 of 94, against a human reference of 26\%; a later release, which adds a
path for each arm of a \texttt{match}, gives B 61 of 67 and A none. Per function
B has 8.8\%, against 0.7 to 7.7\% in the controls, and 5.6\% without the
\texttt{?}: B's files are larger, 781 lines against 81 to 361, and what departs
is the file, the disc's unit.

\subsection{What the trace adds}

Fig.~\ref{fig:born} shows when each code file exceeded the complexity
threshold. Each row runs from file creation to commit 172. A coloured bar
marks commits above the threshold and a dot marks each later touch. Of the
54 code files above the threshold at commit 172 in B, 52 exceeded it at
creation and 37 were never touched again. None of the 80 files added to A
after the redirection exceeded it at creation. In Fig.~\ref{fig:steering}c,
the orbit's tail shows file age and its halo marks threshold exceedance.
The redirection instruction stayed in the instruction file for 140 commits.

\section{Repository Corpus and Classification Tests}\label{sec:corpus}

The corpus serves two purposes: it shows the encoding on real traces, and it
supplies the human reference the alarm of Section~\ref{sec:steering} reads.
It holds five repositories over their
first 172 non-merge commits, all written in Rust: four human controls from two
principal maintainers, ripgrep\footnote{\url{https://github.com/BurntSushi/ripgrep}}
and xsv\footnote{\url{https://github.com/BurntSushi/xsv}} from one,
fd\footnote{\url{https://github.com/sharkdp/fd}} and
bat\footnote{\url{https://github.com/sharkdp/bat}} from another, the latter two
with contributions from others, and exacttex\footnote{\url{https://github.com/camilochs/exacttex}}, built with
code-generating agents. The four human controls predate the tools whose output is
studied here: their first 172 non-merge commits fall between 2014 and 2018 and
took between 31 and 208 days, depending on the repository. exacttex took 11
days. logq, the branch of the steering case of Section~\ref{sec:steering}
that was not redirected, is read beside them as a second agent-built trace, and its 172 commits took 26
hours. A wider reference tests the readings on repositories the alarm was not
built from: thirty Rust command-line repositories, each by a different owner
and none by a maintainer of the four controls, taken in order of stars from a
public search and kept when their first 172 non-merge commits predate June 2021
and are written in Rust. Across the 34, first commits run from 2011 to 2021, and
none of the four quantities that set the agent-built traces apart moves with
the year: their rank correlations with it lie between $-0.05$ and $0.29$, and
the repositories begun from 2019 on lie within the same ranges. The supplementary material gives the search, the rule
and the repositories set aside.

Table~\ref{tab:discriminant} lists, for each quantity the trace measures, where
the two agent-built traces fall against the range of the four human controls
and against that of all 34 human repositories. Six quantities place both
outside the range of the four, on the same side, and four of the six place
them outside the range of all 34. The two agent-built traces had median changes of 119 and 351 lines per commit,
about two and six times the highest human median (58). Their commits also
touched code and test files together more often. The code they write is
rewritten less afterwards, which is the quantity that cannot be read from counts.
The disc draws all three on the beads: the height for the lines, a fill that
empties as the code is rewritten, so that at commit 172 a bead over half empty
is a source-adding commit over half rewritten, and a green ring for code and
tests changed together.  Branch A of the case, built by
the same agents after the redirection, lies outside the 34 on three of the
four, with a median commit of 346 lines; its tests stay in its source files. Fourteen more agent-built repositories, found by a
search of public Rust repositories created since March 2025 and taken in order
of stars, one per owner, each naming a code-generating agent in at least 90\% of
its first 172 commits, test these readings on productions the author did not run. Thirteen
have a median commit larger than any of the 34 human repositories, eleven have
less of their code rewritten later than any, twelve have fewer commits over half
rewritten, eight touch code and test files together more often, and ten have
more commits within ten minutes of the one before; the other five quantities
set apart at most five of them. The case's alarm rule, read against the 34 from
their tenth code file as in Section~\ref{sec:steering}, flags all fourteen,
eleven at commit 32, the earliest it can, and twelve stay above the human
reference at more of their commits than any human repository does. One of them, herdr-reviewr, shows a
drift as it begins: its share of code files exceeding the complexity threshold holds near 22\% to
commit 70, inside the human range, and stays above the range from commit 86: on the disc, new orbits
that arrive lit and halos that light on old ones.

\begin{figure}[t]
\centering
\includegraphics[width=\columnwidth]{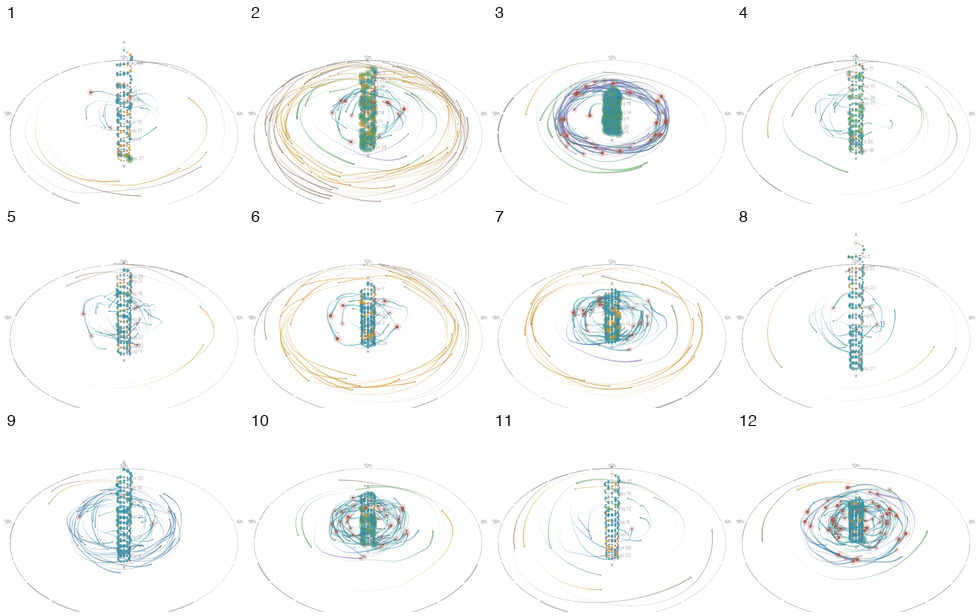}
\caption{Twelve repositories at commit 172, one camera and one set of scales.
Six are agent-built: numbers 2, 3, 6, 7, 10, 12.}
\label{fig:sheet}
\end{figure}

Many productions are read at once on their discs. Twenty-four repositories of
the corpus, twelve human-written and twelve agent-built, were taken at random
and drawn at commit 172 on one sheet, under four labelled examples;
Fig.~\ref{fig:sheet} shows twelve. A reader receives the sheet, the legend of
the marks, which says nothing of what separates the two kinds, and one
instruction: say of each repository which kind it is. Every reading is a fresh
session with the tiles in a new order, at one of three sizes from 480 by 360 to
120 by 90 pixels a repository. The readers are two vision-language models,
Claude Fable 5.2 and gpt-6.2-sol, of two vendors; such models read trends in charts
\cite{bendeck2025}. From the discs, they classified all 24 correctly in 18 of 21
readings, 13 of 15 and 5 of 6, and never fewer than 20. The same repositories
were drawn flat in the same tile in three ways: fourteen charts of the same
measurements, a bar per file or per commit, with numbered axes; the same charts
with no number; and the one chart that sorts best alone, a bar per file with
its lines and its area. From these
the readers sorted all 24 in 3 of 33 readings, and 20 to 22 in the others.
Two charts made for the tile, the bars of lines per commit and a heatmap of ten
of the same quantities, were read beside the discs by the three models at the
two smaller sizes: the models made 8 errors in 288 answers using the discs and 48 using
each of the two charts.

We neutralised one channel family at a time. Uniform bead sizes yielded 16
errors in 288 answers, a uniform axis 24 errors, removing halos 8, and removing
area cues 2. Readings of six further quantities by the second model are in
the archive. The discs were drawn without the
fill of the beads, which only some documents carry. Given the same
measurements as text, 56,000 values and no summary of them, the three models
sort all 24 in every reading; the text takes 149,838 to 159,091 tokens of input and the sheet of
discs 1,187 to 6,935, as the services report.

Each of the 24 repositories was read the same way, drawn beside ripgrep at
commits 32 and 172, and the reader also said whether it would raise an alarm.
gpt-6.2-sol and Kimi K3.1 Pro read the 48 images. They
raised the alarm for 20 and 19 of the 24 images of agent-built repositories and
for 1 and 2 of the 24 of human-written ones, and their answer on the share
agreed with what the viewer drew in 42 and 40 of the 48 images. With ten halos
or fewer they counted them exactly in 29 and 27 of 32 images; with more, 85
and 65\% of them in the median.

\begin{figure}[t]
\centering
\includegraphics[width=\columnwidth]{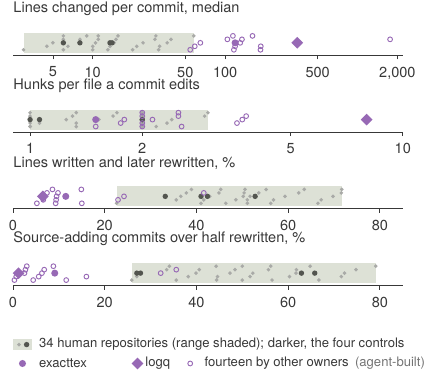}
\caption{Four quantities of the production process, measured from the history of
each repository over its first 172 non-merge commits, for 34 human
repositories (dots, the four controls darker, their range shaded), for two
agent-built repositories, exacttex and logq, the branch of the steering case
that was not redirected, and for the fourteen by other owners (open circles).
The two upper rows are logarithmic; the last is over source-adding commits.}
\label{fig:signature}
\end{figure}

In Table~\ref{tab:discriminant}, four quantities do not separate the two traces.
Fig.~\ref{fig:signature} draws four quantities of the table for every
repository, three that separate and one that does not, with the human range
shaded.

\begin{table}[!t]
\caption{Where the two agent-built traces fall against the four human
controls and against all 34 human repositories, over the first 172 non-merge
commits. A quantity separates them (yes) when both agent-built traces lie
outside the range of all 34, on the same side; a dagger marks one that lies
outside the four controls only. The quantity without a channel is read in the panels.}
\label{tab:discriminant}
\centering
\footnotesize
\setlength{\tabcolsep}{2.2pt}
\renewcommand{\arraystretch}{1.1}
\begin{tabular}{@{}l >{\raggedright}p{2.0cm} r r r r c@{}}
\toprule
Channel & Quantity & exacttex & logq & controls & 34 human & sep. \\
\midrule
bead height & lines per commit, median & 119 & 351 & 6--14 & 3--58 & yes \\
bead width & files per commit, median & 3 & 3 & 1 & 1--3 & \textdagger \\
bead ring & commits touching code and test files & 35\% & 51\% & 1--10\% & 0--15\% & yes \\
bead grey & whitespace-only share & 0.9\% & 0.6\% & 1.2--6.5\% & 0.4--57\% & \textdagger \\
bead fill & lines later rewritten & 11.5\% & 6.5\% & 33--53\% & 23--72\% & yes \\
bead fill & commits adding source, over half rewritten & 9.1\% & 1.2\% & 27--66\% & 26--79\% & yes \\
\midrule
ripple & hunks per file & 1.5 & 8.0 & 1.0--2.0 & 1.0--3.0 & no \\
axis & forward gaps under 10 minutes & 47\% & 60\% & 23--50\% & 10--52\% & no \\
--- & deletions in files at most 10 commits old & 17\% & 13\% & 7--32\% & 4--69\% & no \\
speed & files untouched in 20 commits & 95\% & 76\% & 10--79\% & 8--79\% & no \\
\bottomrule
\end{tabular}
\end{table}

\section{Limitations}\label{sec:limits}

Table~\ref{tab:discriminant} rests on two agent-built traces from one setup,
checked on fourteen more by other owners, against 34 human repositories of which
four, by two principal maintainers, set the alarm. The observed separation is specific to these traces. The sample does not
establish whether it generalises to a broader population of producers. The corpus is Rust and the alarm
reads one measure. Whether complexity predicts later difficulty for agents is
open \cite{patel2026}.

The reading experiments evaluated vision-language models. For human readers,
we estimated mark separation one channel at a time using published perception
thresholds (Section~\ref{sec:model}). Human reading performance on the discs
was not measured.

The history records what was changed, and a low share of rewritten lines has
two readings it cannot separate: code that was right the first time, and code
that was never revisited. Commit granularity is part of the production setup: the agents of the steering case commit
about once per task, a person commits when they choose, and lines per commit, activity
and age measure that habit together with the code.

The steering case is one run of each branch. It shows that a drift and its
correction appear on the channel the alarm reads, and it does not estimate how
often a redirection works.

\section{Conclusion}

Code Currents draws repository histories as discs on shared scales so that
sustained departures from a reference can be tracked as a codebase grows.
In the Rust corpus, fifteen of sixteen agent-built repositories exceeded the
highest human median for lines changed per commit (34 repositories). In
a separate three-model comparison with compact charts, disc sheets yielded
8 errors in 288 classifications; the bar chart and heatmap each yielded 48.
In the steering case, the computed alarm triggered the fork at commit 32,
which three models reproduced retrospectively from disc images. At commit 172,
2.1\% of code files exceeded the complexity threshold in the redirected
branch and 80.6\% in the other branch.

\section*{Data and Code Availability}
Code Currents is publicly available and free to use at
\url{https://codecurrents.artificialfallibility.com}. A video of the viewer
in motion accompanies the paper as supplementary material. The protocol of the
steering case, its transcripts and ledgers, the measured data of every
repository, the sheets, prompts and answers of the reading tests, and the code that renders every figure are archived on Zenodo (\url{https://doi.org/10.5281/zenodo.24846338}).

\section*{Acknowledgments}
The author used Claude Code (Anthropic) to run the experiments, as the
code-generating agent of the steering case in Section~\ref{sec:steering}, to
write the code that renders the figures, and to polish the writing of the
paper.

\balance
\end{document}